\documentclass[10pt,twocolumn,letterpaper]{article}

\usepackage[pagenumbers]{cvpr}

\input{preamble}
\usepackage{placeins,stfloats,float}

\definecolor{cvprblue}{rgb}{0.21,0.49,0.74}
\usepackage[pagebackref,breaklinks,colorlinks,allcolors=cvprblue]{hyperref}

\newcommand{\appref}[1]{Appendix~\ref{#1}}
\newcommand{\apprefrange}[2]{Appendix~\ref{#1}--\ref{#2}}

\def\confName{CVPR}
\def\confYear{2027}

\title{Executable but Not Composable: Diagnosing Compositional Generalization Failures in Vision-Language-Action Models}

\author{%
  Zhaoyang Shi$^{1,2}$ \quad Xin Zhou$^{1}$ \quad Xinzhu Dong$^{1,2}$ \quad
  Miao Jin$^{1,2}$ \quad Wuxuan Gong$^{1}$\\
  Chen Wei$^{1}$ \quad Xiaobo Liu$^{3,1}$ \quad Jitong Huo$^{2}$ \quad
  Pengbo Wang$^{2}$ \quad Weiran Xu$^{2}$\\[0.4em]
  $^{1}$ZigLeap Inc. \qquad $^{2}$Beijing University of Posts and Telecommunications\\
  $^{3}$Beijing University of Technology%
}

\begin{document}
\raggedbottom
\maketitle
\addtocontents{toc}{\protect\setcounter{tocdepth}{-1}}
\begin{abstract}
Vision-language-action (VLA) models have shown strong performance across a wide range of robotic manipulation tasks. As they are extended to more complex tasks, a natural requirement is compositional generalization, the ability to execute novel combinations of learned skills. However, current VLAs often fail at such recombination, and the reasons for this failure remain poorly understood.
In this work, we study compositional generalization in VLAs through four progressively stricter levels, from executing low-level skills (e.g., moving the end-effector or closing the gripper) to following unseen multi-step plans composed of learned skills.
We find that fine-tuned VLAs often rely on visual shortcuts rather than follow instructions, even for a single low-level skill. Skills that succeed individually remain fragile when chained, and following multi-step plans requires training on them. Most notably, even with such training, policies almost completely fail to recombine learned skills into an unseen task, although every constituent skill remains executable in isolation.
Our analysis traces these failures to three factors: late termination of completed skills, early activation of upcoming skills, and limited coverage of skill combinations in pretraining.
Targeting these factors, we highlight the value of compositional coverage in pretraining and show that supervision at skill boundaries and hierarchical execution substantially alleviate such failures, pointing to concrete directions for building compositional VLAs.
\end{abstract}

\begingroup
\microtypesetup{protrusion=true}
\section{Introduction}
\label{sec:intro}

\begin{figure}[t]
  \centering
  \captionsetup{skip=5pt}
  \includegraphics[width=0.65\linewidth]{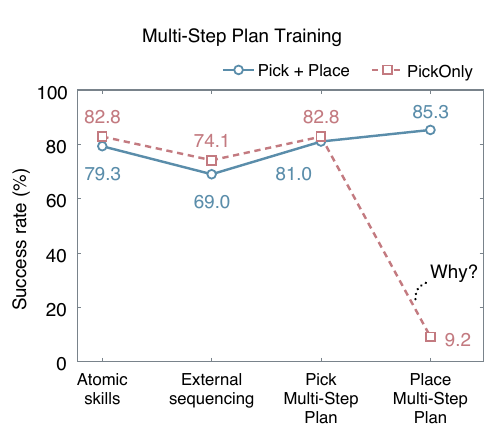}
  \caption{Failure of compositional generalization. Both models receive atomic skill supervision for Pick and Place; multi-step plan supervision covers PickOnly or Pick+Place, as indicated. Each point reports the best result across evaluated checkpoints for that model and level. }
  \label{fig:compositional_generalization_failure}
\end{figure}

Vision-Language-Action (VLA) models have emerged as a promising foundation for general-purpose robotic manipulation ~\cite{physicalintelligence2026pi07}. Built on pretrained vision-language models and trained on large and diverse robot datasets, these models can generalize to new objects, environments, and instructions~\cite{black2025pi05,physicalintelligence2026pi07}. As their capabilities grow, VLAs are increasingly expected to go beyond individual skills and solve complex, multi-step tasks~\cite{shi2025hirobot}.

Solving such tasks requires compositional generalization: the ability to execute novel combinations of learned skills.
For instance, if a policy can move its end-effector and control its gripper, and has learned to combine these skills into a multi-step pick task, can it recombine them into an unseen place task? Prior work suggests this is far from guaranteed: even covering every constituent element in training does not ensure success when they are recombined~\cite{wang2026diagnosing}.
Such failures are also hard to diagnose, since final task success alone cannot tell whether the constituent skills themselves are weak, whether chaining them together fails, or whether the policy simply cannot organize learned skills into a new combination.

To disentangle these factors, we design a four-level evaluation framework centered on atomic skill instructions and multi-step plans.
An atomic skill instruction specifies a single \textbf{atomic skill}, i.e., a low-level operation such as moving the end-effector toward a target, rotating the gripper, or opening and closing it, while a \textbf{multi-step plan} describes a complete sequence of atomic skills that accomplishes a task such as picking or placing an object. A VLA is required to execute
(1) a single atomic skill instruction,
(2) a sequence of atomic skill instructions, each issued once the preceding skill completes,
(3) a multi-step plan seen during training, and
(4) a multi-step plan unseen during training.
Since each level adds one requirement to the previous one, comparing adjacent levels pinpoints where each failure arises.

We instantiate the framework in RoboCasa365~\cite{robocasa365} with $\pi_{0.5}$~\cite{black2025pi05}, and find a distinct failure at each level.
At Level I, the model under standard fine-tuning often follows the visual scene rather than the instruction. We improve its instruction following with counterfactual supervision~\cite{glossop2026cast}, which raises the response rate for moving to a target point from 1.0\% to 88.0\%. However, at Level II, about 30\% of instances where all skills succeed independently still fail when those skills are chained. At Level III, without training on multi-step plans, the model executes them autonomously in only 5.2\% of instances, despite its reliable atomic skills. At Level IV, even with such training, the model fails to transfer to unseen multi-step plans: when multi-step plans are provided only for picking, it succeeds on just 9.2\% of placing instances despite training on their constituent atomic skills, compared with 85.3\% when placing plans are also included (Fig.~\ref{fig:compositional_generalization_failure}).

Why does compositional generalization fail? Our analysis points to three factors, two in how the model executes and one in what it learns. The first two arise because the model's current action is influenced not only by the current stage of the multi-step plan, but also by completed and upcoming ones. \textbf{(1) Late skill termination:} a completed skill keeps constraining subsequent actions; keeping a completed movement in the instruction suppresses the gripper opening that should follow, whereas removing it restores the correct behavior. \textbf{(2) Early skill activation:} upcoming skills bias current actions before their turn, making transitions between skills unreliable; altering only a later stage of the multi-step plan shifts the model's current motion toward that stage. To prevent such interference, we explore counterfactual supervision at skill boundaries and hierarchical execution, both of which substantially improve success on unseen multi-step plans. Beyond execution, a third factor lies in what the model learns. \textbf{(3) Limited pretraining coverage:} training on picking plans alone does not establish placing-plan execution, but can retain this ability when it has been learned beforehand, highlighting the value of compositional experience in pretraining. These results suggest that compositional generalization requires both control over when each skill takes effect and when it ends, and diverse skill combinations in pretraining.

Our contributions are threefold. First, we propose a four-level evaluation framework that localizes where compositional generalization fails in VLAs. Second, we show that mastering atomic skills and seen multi-step plans does not yield compositional generalization. Third, we trace this failure to limited pretraining coverage, late skill termination, and early skill activation, and mitigate the latter two with counterfactual supervision at skill boundaries and hierarchical execution.

\par
\endgroup

\section{Problem Formulation}
\label{sec:Studying Compositional Generalization in VLAs}

\ifnum\value{figure}<1\relax
  \setcounter{figure}{1}
\fi
\begin{figure*}[t]
  \centering
  \includegraphics[width=0.80\textwidth]{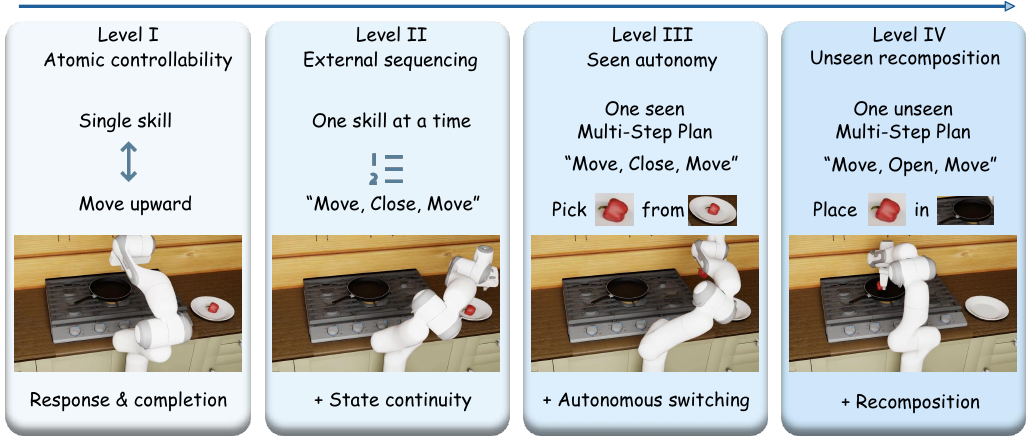}
  \caption{Four-level evaluation framework with progressively stricter execution requirements. The final level holds out target multi-step plans from training while retaining supervision for their constituent atomic skills.}
  \label{fig:four_level_evaluation}
\end{figure*}

\subsection{Multi-granularity Instructions}
\label{sec:multi and full plan}

We annotate manipulation demonstrations using four
instruction forms that vary in their levels of
abstraction and execution detail.
Table~\ref{tab:instruction_forms} provides examples
of each form, with detailed instruction templates
presented in \appref{sec:supp_instruction_templates}.

\textbf{Task} specifies the overall
manipulation goal, which may comprise multiple
subtasks. \textbf{Subtask} specifies a constituent
goal that contributes to the completion of a task.

\textbf{Atomic Skill} specifies a reusable,
low-level operation. We define seven atomic skill
types: move to point, move direction, gripper close,
gripper open, rotate, base move, and base rotate.
For move to point, $[x,y]$ denotes the target
end-effector position in the left-camera image,
where $x,y\in[0,255]$.

\textbf{Multi-Step Plan} specifies an
ordered sequence of atomic skills $P=(g_1,\ldots,g_K)$
for accomplishing a subtask, expressed as
natural-language instructions. Each stage $g_k$
defines one or more atomic skills, along with
their execution parameters and constraints.
A stage may involve concurrent operations,
such as movement and rotation.

\begin{table}[t]
\centering
\caption{Four instruction forms illustrated using
one manipulation demonstration.
Stage numbers indicate execution order.}
\label{tab:instruction_forms}
\footnotesize
\setlength{\tabcolsep}{3pt}
\renewcommand{\arraystretch}{1.08}
\begin{tabular}{
@{}
>{\raggedright\arraybackslash}p{0.24\columnwidth}
>{\raggedright\arraybackslash}p{
\dimexpr0.76\columnwidth-2\tabcolsep\relax}
@{}
}
\toprule
\textbf{Instruction Type} & \textbf{Example} \\
\midrule

Task &
Pick the apple from the counter and place it
in the cabinet. \\

\addlinespace[3pt]
Subtask &
Place the apple in the cabinet. \\

\addlinespace[3pt]
Atomic Skill &
Move the end effector to $[190,134]$. \\

\addlinespace[3pt]
Multi-Step Plan &
\textbf{1.} Move the end effector to $[230,178]$.\newline
\textbf{2.} Open the gripper.\newline
\textbf{3.} Move the end effector to $[190,134]$. \\

\bottomrule
\end{tabular}
\end{table}

\subsection{Four-level evaluation framework}
\label{sec:four_level_evaluation}

Compositional generalization requires a policy to execute
unseen multi-step plans using previously learned atomic skills.
However, failure on an unseen plan does not reveal whether
the underlying limitation lies in atomic control, sequential
skill execution, autonomous stage coordination, or the ability
to generalize across skill compositions.
We therefore introduce a four-level evaluation framework
that progressively isolates these capabilities
(Fig.~\ref{fig:four_level_evaluation}).
The first three levels establish increasingly demanding
conditions for skill composition, while the fourth examines
whether autonomous composition transfers to unseen plans.

\paragraph{Level I: Atomic controllability.}
Can the policy correctly follow atomic skill instructions and
complete individual skills?
We evaluate both atomic instruction following, which
tests whether the policy executes the instructed control
behavior, and isolated skill completion, which tests whether
each skill succeeds from its expert segment-start state.
This level establishes whether the constituent skills are
controllable before evaluating their composition.

\paragraph{Level II: Sequential execution under external scheduling.}
If the model can reliably execute individual atomic skills, can individually executable skills be composed into a continuous multi-step plan when skill transitions are guided by an external controller?
The policy executes a serial sequence of atomic skills without environment resets.
An external scheduler provides one skill instruction at a time and advances upon a predefined transition condition. By removing resets while externally controlling stage transitions, this level isolates failures in continuous state handoff between skills.

\paragraph{Level III: Autonomous Execution of Seen Multi-Step plans.}
Without external guidance on skill transitions, can the policy autonomously coordinate the execution of familiar skill compositions?
The policy receives the complete multi-step plan at rollout
start and must determine which stage to execute and when
to advance, without external scheduling. We compare models trained with and without multi-step plan instructions on the same instances, using plan structures covered during fine-tuning. We also evaluate subtask instructions to measure goal-conditioned execution without exposing the skill sequence.

\paragraph{Level IV: Recomposition into unseen Multi-Step plans.}
Can the policy transfer its autonomous composition ability to multi-step plans not covered by training supervision?
We follow the autonomous execution setup of Level III, but evaluate multi-step plans not covered by fine-tuning.
We consider two settings. In the \emph{within-subtask} setting, the policy is trained on some Pick plan structures and evaluated on different
Pick structures. In the \emph{cross-subtask} setting, the policy is trained with Pick subtask and multi-step plan instructions, but
not their Place counterparts, and is evaluated on Place
multi-step plans. In both settings, training includes the constituent
atomic skills of the evaluated plans.
Here, ``unseen'' refers to the fine-tuning data, without
assuming that related compositions were absent from
pretraining.

\subsection{Experimental Setup}
\label{sec:evaluation_platform_data}
\paragraph{Evaluation Platform and Data.} We conduct our experiments in RoboCasa365~\cite{robocasa365} using $\pi_{0.5}$~\cite{black2025pi05}. Our dataset consists of 1,939 demonstration trajectories spanning 18 Pick-and-Place task categories from RoboCasa's atomic-task pretraining dataset. We annotate each demonstration at multiple instruction granularities. In particular, each atomic skill instruction is aligned with the observations, robot states, and actions in its corresponding trajectory segment. These annotations allow us to systematically vary instruction granularity and training coverage across the four evaluation levels.

\paragraph{Training Configurations.}
We consider three fine-tuning configurations with different instruction mixtures, summarized in Table~\ref{tab:model_training_supervision}. TaskOnly uses task-level supervision, SkillMix additionally incorporates subtask and atomic skill instructions, and PlanMix further introduces multi-step plan supervision by replacing a subset of atomic skill training samples with multi-step plan samples. We additionally consider counterfactual supervision for atomic skills, denoted by $\mathrm{CF}=n$, where $n$ indicates the number of counterfactual samples per training batch. The counterfactual data construction is described in Sec.  \ref{sec:establishing_atomic_controllability}. To evaluate cross-subtask recomposition, we introduce a PickOnly setting that restricts subtask and multi-step plan supervision to Pick, while retaining atomic skill and counterfactual supervision for both Pick and Place.

\paragraph{Evaluation Protocol.} Training and closed-loop evaluation use separate episodes. All models share the same observation and action representations. Within each comparison, models are evaluated on identical test instances, initial states, and control-step budgets to ensure controlled comparisons. Experiment-specific evaluation sets and checkpoint selection are described alongside the corresponding results in Sec. \ref{sec:execution_and_recomposition}.

\begin{table}[t]
  \centering
  \caption{
    Instruction types used for policy fine-tuning.
    PlanMix replaces a subset of atomic skill samples
    with multi-step plan samples.
  }
  \label{tab:model_training_supervision}

  \small
  \setlength{\tabcolsep}{3pt}
  \renewcommand{\arraystretch}{1.15}

  \begin{tabular}{@{}lcccc@{}}
    \toprule
    \textbf{Policy}
      & \textbf{Task}
      & \textbf{Subtask}
      & \textbf{\shortstack{Atomic\\Skill}}
      & \textbf{\shortstack{Multi-Step\\Plan}} \\
    \midrule
    \textbf{TaskOnly}
      & $\checkmark$ & -- & -- & -- \\
    \textbf{SkillMix}
      & $\checkmark$ & $\checkmark$ & $\checkmark$ & -- \\
    \textbf{PlanMix}
      & $\checkmark$ & $\checkmark$ & $\checkmark$ & $\checkmark$ \\
    \bottomrule
  \end{tabular}
\end{table}

\alignedcvprsection{Learning to Execute Does Not Guarantee Learning to Recompose}
\label{sec:execution_and_recomposition}

\begin{figure*}[t]
  \centering
  \includegraphics[width=0.80\textwidth]{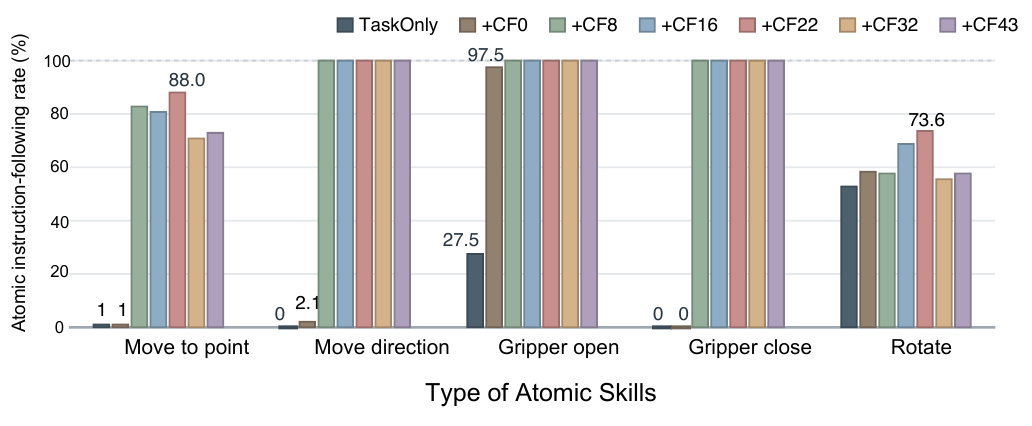}
  \caption{Atomic skill instruction-following rates. Each bar reports the best result across evaluated checkpoints for that model and metric; model definitions are given in Sec.~\ref{sec:evaluation_platform_data}.}
  \label{fig:instruction_following}
\end{figure*}

We separate learning to organize and execute atomic skills from generalizing this ability to new compositions. The first three levels evaluate execution capabilities to establish reference baselines, while the fourth tests transfer to unseen multi-step plans.

\alignedcvprsubsection{Level I: How Can Atomic Controllability Be Established?}
\label{sec:establishing_atomic_controllability}

Following Level I of our evaluation framework, we first assess atomic controllability through atomic instruction following and isolated skill completion. We begin with instruction following, comparing TaskOnly and SkillMix under different instructions. Despite receiving atomic skill instruction supervision, SkillMix achieves an instruction-following rate of only 1.0\% for move to point and 0\% for gripper close  (Fig.~\ref{fig:instruction_following}). Multi-granularity instruction supervision does not lead to atomic instruction following.

This finding draws our attention to visual shortcuts: visual scenes and robot states can predict expert actions, allowing the policy to ignore instruction differences~\cite{fang2026liberocf}. To break this reliance, we introduce counterfactual (CF) supervision that pairs the same observation and robot state with different instructions and their corresponding actions~\cite{glossop2026cast}. Specifically, we sample frames within training atomic skill segments, hold observations and robot states fixed, vary the movement target, rotation direction, or gripper command, and generate execution-verified actions in simulation (\appref{sec:supp_cf_construction}).
We augment SkillMix with 8, 16, 22, 32, or 43 CF samples per training batch to compare atomic instruction following across different CF proportions.

\textbf{Counterfactual supervision substantially improves atomic instruction following.} Across the tested CF proportions, SkillMix variants achieve 100\% instruction following on move direction, gripper open, and gripper close. SkillMix (CF=22) raises move to point instruction following from SkillMix's 1.0\% to 88.0\%. Higher CF proportions do not consistently improve performance, and gains on Rotate remain modest (Fig.~\ref{fig:instruction_following}).

However, improved atomic instruction following does not guarantee skill completion. We therefore evaluate isolated skill completion on 58 Pick instances. Starting each skill from its initial state in the demonstration. Table~\ref{tab:independent_skill_completion} reports all-skill completion rates; task compositions and per-skill results are provided in \appref{sec:supp_pick_independent_completion}.

\begin{table}[htbp]
  \caption{All-skill completion on 58 Pick instances (\%). Isolated requires every skill to succeed independently; Sequential requires all skills to succeed in one externally scheduled rollout.  $S_{B\mid A}$ is defined in Eq.~\ref{eq:sequential_given_independent}. PlanMix variants provide execution baselines for subsequent experiments. For each model, we select the checkpoint with the highest isolated all-skill completion rate and use it for all three metrics.}
  \label{tab:independent_skill_completion}
  \label{tab:sequential_skill_execution}
  \centering
  \footnotesize
  \setlength{\tabcolsep}{3pt}
  \renewcommand{\arraystretch}{0.92}
  \begin{tabular*}{\columnwidth}{@{\extracolsep{\fill}}lrrr@{}}
    \toprule
    \textbf{Model} & \textbf{Isolated} & \textbf{Sequential} & \(S_{B\mid A}\) \\
    \midrule
    TaskOnly & 62.10 & 31.00 & 41.70 \\
    SkillMix & 63.80 & 56.90 & 83.80 \\
    SkillMix(CF=22) & 86.20 & 65.50 & 70.00 \\
    PlanMix & 58.60 & 48.30 & 73.50 \\
    PlanMix(CF=22) & 79.30 & 67.20 & 78.30 \\
    PlanMix(CF=22, Pick-only) & 82.80 & 60.30 & 70.80 \\
    \bottomrule
  \end{tabular*}
\end{table}

\textbf{Counterfactual supervision also improves isolated skill completion.} SkillMix (CF=22) raises isolated all-skill completion from 63.8\% for SkillMix to 86.2\% (Table~\ref{tab:independent_skill_completion}). We next examine whether independently successful skills can also succeed when executed sequentially.

\alignedcvprsubsection{Level II: Can Models Execute Atomic Skills Sequentially?}
\label{sec:sequential_atomic_skill_execution}

Level II adds continuous execution: each skill must now succeed from the state left by its predecessor~\cite{zhang2026robocombine}. We evaluate externally scheduled execution without resetting the environment between skills (Sec.~\ref{sec:four_level_evaluation}). Using the same 58 instances and paired model checkpoints, we measure the fraction of instances succeeding in sequence among those where all skills succeed in isolation:
\begin{equation}
    S_{B\mid A} = \frac{\sum_{i=1}^{N} A_i B_i}{\sum_{i=1}^{N} A_i},
    \label{eq:sequential_given_independent}
\end{equation}
where $A_i$ and $B_i$ indicate all-skill completion in isolation and in a single sequential rollout, respectively, and $N$ is the number of test instances.

\textbf{Isolated skill success does not guarantee successful sequential execution.} For SkillMix(CF=22), 30\% of the instances where every skill succeeds individually still fail when executed in sequence (Table~\ref{tab:independent_skill_completion}), and other models show a similar gap. Thus, skill composition encounters difficulties even when stage transitions are externally controlled. We next remove this assistance to test autonomous execution.

\alignedcvprsubsection{Level III: Can Models Execute Seen Multi-Step Plans Autonomously?}
\label{sec:autonomous_full_plan_execution}

Level III removes the external scheduler: given a complete Multi-Step Plan, the policy must determine which stage to execute and when to advance. On the same 58 Pick instances, we compare Multi-Step Plan inputs with Subtask inputs, which specify only the goal. We compare TaskOnly, SkillMix, and SkillMix (CF=22) with PlanMix and PlanMix (CF=22) to test whether atomic skill supervision supports autonomous plan execution or whether Multi-Step Plan supervision is needed (\appref{sec:supp_training_variants}). PlanMix (CF=22, Pick-only) is also evaluated on seen Pick plans, establishing its execution capability before testing unseen Place plans in Level IV.

\begin{table}[htbp]
  \caption{Autonomous execution on 58 seen Pick instances. Success requires the object to remain grasped and lifted at the end of the rollout. Each model uses its best evaluated checkpoint separately for each input mode.}
  \label{tab:seen_pick_autonomous_execution}
  \centering
  \footnotesize
  \setlength{\tabcolsep}{3pt}
  \renewcommand{\arraystretch}{0.92}
  \begin{tabular*}{\columnwidth}{@{\extracolsep{\fill}}lrr@{}}
    \toprule
    \textbf{Model} & \textbf{Subtask (\%)} & \textbf{Multi-Step Plan (\%)} \\
    \midrule
    TaskOnly & 55.20 & 19.00 \\
    SkillMix & 74.10 & 20.70 \\
    SkillMix(CF=22) & 65.50 & 5.20 \\
    PlanMix & 79.30 & 75.90 \\
    PlanMix(CF=22) & 82.80 & 81.00 \\
    PlanMix(CF=22, Pick-only) & 87.90 & 82.80 \\
    \bottomrule
  \end{tabular*}
\end{table}

\textbf{Atomic controllability does not ensure autonomous Multi-Step Plan execution.} SkillMix achieves 74.1\% success with Subtask instructions but only 20.7\% with Multi-Step Plans. SkillMix (CF=22) achieves only 5.2\% plan success. With Multi-Step Plan supervision, PlanMix and PlanMix (CF=22) reach 75.9\% and 81.0\%, respectively (Table~\ref{tab:seen_pick_autonomous_execution}). We next examine whether PlanMix can autonomously execute unseen compositions.

\alignedcvprsubsection{Level IV: Can Models Achieve Compositional Generalization?}
\label{sec:compositional_generalization_evaluation}

Level IV tests whether PlanMix can autonomously execute unseen compositions. We retain training supervision for the constituent Atomic Skills but hold out their target Multi-Step Plans. We examine two settings: unseen Multi-Step Plans within a Subtask and across Subtasks.

\paragraph{Unseen multi-Step plans within a subtask.} Within Pick, we train PlanMix and PlanMix (CF=22) while separately holding out a three-stage or five-stage plan structure, retaining supervision for the constituent Atomic Skills. We evaluate 33 instances of the held-out three-stage structure and 61 of the held-out five-stage structure, using 33 additional instances of a seen structure as a reference (\appref{sec:supp_within_subtask_holdouts}).

\begin{table}[t]
  \caption{Success rates (\%) on seen and held-out Pick Multi-Step Plans. Both holdout settings use the same seen structure as a reference. Structure definitions are provided in \appref{sec:supp_within_subtask_holdouts}.}
  \label{tab:within_subtask_generalization}
  \centering
  \footnotesize
  \setlength{\tabcolsep}{3pt}
  \renewcommand{\arraystretch}{0.92}
  \begin{tabular*}{\columnwidth}{@{\extracolsep{\fill}}llrr@{}}
    \toprule
    \textbf{Model} & \shortstack[l]{\textbf{Held-out structure}} & \textbf{Seen} & \textbf{Unseen} \\
    \midrule
    PlanMix & Three-stage & 81.8 & 60.6 \\
    PlanMix (CF=22) & Three-stage & 84.8 & 75.8 \\
    PlanMix & Five-stage & 81.8 & 47.5 \\
    PlanMix (CF=22) & Five-stage & 75.8 & 62.3 \\
    \bottomrule
  \end{tabular*}
\end{table}

CF supervision improves held-out success from 60.6\% to 75.8\% for the three-stage structure and from 47.5\% to 62.3\% for the five-stage structure (Table~\ref{tab:within_subtask_generalization}). However, training still includes many Pick demonstrations with similar instructions, observations, and states. Success may therefore reflect familiar Pick behaviors rather than skill recomposition. To test genuine compositional generalization, we next evaluate unseen Multi-Step Plans across Subtasks.

\paragraph{Unseen multi-skill plans across subtasks.} We train PlanMix (CF=22, Pick-only) with Subtask and Multi-Step Plan supervision restricted to Pick, while retaining Atomic Skill and CF supervision for both Pick and Place. The model therefore learns the constituent skills of Place without training on their complete plans. We first evaluate autonomous Place execution on 100 CounterToCabinet instances, then extend the evaluation to 10 additional task types, yielding 217 instances in total. PlanMix (CF=22), which receives Place plan supervision, serves as a reference.

\begin{table}[htbp]
  \caption{Place Multi-Step Plan success rates across 11 task types.
  PlanMix (CF=22, Pick-only) receives no Place plan supervision;
  PlanMix (CF=22) receives it and serves as a reference.}
  \label{tab:place_full_plan_generalization}
  \centering
  \footnotesize
  \setlength{\tabcolsep}{3pt}
  \renewcommand{\arraystretch}{0.92}
  \begin{tabular*}{\columnwidth}{@{\extracolsep{\fill}}lrrr@{}}
    \toprule
    \textbf{Place task type} & \(N\)
      & \multicolumn{2}{c@{}}{\textbf{Success rate (\%)}} \\
    \cmidrule(l){3-4}
    & & \shortstack{\textbf{PlanMix}\\\textbf{(CF=22, Pick-only)}}
      & \shortstack{\textbf{PlanMix}\\\textbf{(CF=22)}} \\
    \midrule
    DrawerToCounter       & 10  & 30.00 & 60.00 \\
    StoveToCounter        & 10  & 10.00 & 60.00 \\
    CounterToStandMixer   & 10  & 20.00 & 90.00 \\
    MicrowaveToCounter    & 10  & 10.00 & 70.00 \\
    CabinetToCounter      & 21  & 4.80  & 95.20 \\
    CounterToStove        & 10  & 10.00 & 10.00 \\
    FridgeDrawerToShelf   & 16  & 25.00 & 100.00 \\
    ToasterToCounter      & 10  & 20.00 & 100.00 \\
    CounterToCabinet      & 100 & 1.00  & 94.00 \\
    CounterToMicrowave    & 10  & 20.00 & 80.00 \\
    SinkToCounter         & 10  & 20.00 & 80.00 \\
    \midrule
    \textbf{Overall} & \textbf{217}
      & \textbf{9.20} & \textbf{85.30} \\
    \bottomrule
  \end{tabular*}
\end{table}

\textbf{Atomic controllability and seen-plan execution do not ensure compositional generalization.} Despite learning the constituent Atomic Skills and autonomously executing seen Pick plans, PlanMix (CF=22, Pick-only) succeeds on only 9.2\% of the 217 Place instances. PlanMix (CF=22), which receives Place plan supervision, reaches 85.3\% (Table~\ref{tab:place_full_plan_generalization}). This gap shows that learning individual skills and executing seen plans do not automatically enable their recomposition. We next investigate the causes of this failure.

\section{Why Does Recomposition Fail?}
\label{sec:4_Why Does Recomposition Fail?}

The preceding results highlight a gap between acquiring individual skills and recomposing them into unseen multi-step tasks. In this section, we examine three potential sources of this failure: limited coverage of skill compositions, failure to release constraints from completed stages, and premature influence from future stages. Building on these findings, we explore mitigation strategies and demonstrate their effectiveness.

\alignedcvprsubsection{Limited Compositional Coverage in Pretraining}
\label{sec:limited_compositional_coverage}

\textbf{Diagnosis.} Why does learning Pick plans and the constituent skills of Place fail to support Place execution? PlanMix (CF=22) shows that the same architecture can execute Place when its plans are included in training. The difficulty therefore points to what the training supervision establishes. Atomic skill supervision teaches individual operations, but does not specify how they should be used in an unseen multi-step plan. Classic compositionality research distinguishes mastering primitives from recombining them~\cite{lake2018generalization}; recent robotics analysis similarly emphasizes coverage of action-relevant dependencies between instruction elements~\cite{wang2026diagnosing}. Limited composition coverage may therefore allow models to learn individual skills and familiar plans without learning reusable ways to compose them~\cite{wiedemer2023firstprinciples}.

\paragraph{Hypothesis 1: Pretrained compositional capabilities can survive post-training.} Task-specific post-training covers limited compositions, so broader pretraining may provide compositional experience. In a data-matched ablation, \(\pi_{0.7}\) finds that removing the most task-diverse pretraining data harms unseen-task performance more than removing the same amount at random~\cite{physicalintelligence2026pi07}. We test whether previously learned plan execution can survive Pick-only post-training using a two-stage model. First, we train PlanMix (CF=22) with both Pick and Place plans for 15k updates. We then continue with the Pick-only recipe, removing Place subtask and multi-step plan supervision while retaining its atomic skill and CF supervision. This model achieves 85.7\% Place success on the 217-instance evaluation set, compared with 9.2\% for the model trained directly with the Pick-only recipe. The two-stage result shows that previously learned plan execution can persist after its supervision is removed.

\paragraph{Takeaway 1.} \emph{Pretraining should cover both atomic skills and how they are composed. Post-training can retain previously learned execution capabilities~\cite{liu2026resistant} even when its supervision cannot establish them. For compositional generalization, the value of pretraining therefore lies in both executable skills and ways of organizing them that subsequent post-training can preserve.}

\subsection{The Failure to Terminate a Completed Stage}
\label{sec:failure_to_terminate}

\textbf{Diagnosis.} Given only a move direction instruction from object-holding states, PlanMix (CF=22, Pick-only) outputs gripper-opening actions in 175 of 217 Place instances (80.6\%), although release is not requested. We retrain the model with ``keep the gripper closed'' added to move direction and move to point instructions. This prevents premature release during isolated movement. However, when movement is followed by gripper opening, the model keeps the gripper closed after reaching the placement location. Maintaining a constraint does not teach the model when to end it. CycleVLA also emphasizes the importance of precise skill termination and learns an explicit stop signal~\cite{ma2026cyclevla}. This motivates us to examine whether a completed stage continues to constrain subsequent actions.

\paragraph{Hypothesis 2: Completed stages continue to constrain subsequent actions.} If a completed movement stage suppresses gripper opening, removing its instruction should restore the response. We select 50 CounterToCabinet instances and restore the demonstration states where movement has finished but the gripper still holds the object. Using this retrained model and identical observations and robot states, we compare the complete multi-step plan, the remaining plan with the completed stage removed, and a standalone gripper open instruction. Within eight control steps, the remaining plan and standalone instruction trigger gripper opening in 100\% of instances, compared with 6\% for the complete plan. Removing the completed stage also raises Place success from 6\% to 96\% (Table~\ref{tab:completed_prefix_effect}). These results show that a completed stage can prevent an otherwise executable skill from taking effect.

\begin{table}[htbp]
  \caption{Effect of removing the completed stage across 50 CounterToCabinet instances. All inputs use the same retrained model and identical initial states. Gripper opening is measured within eight control steps. Remaining Multi-Step Plan removes the completed stage; ``---'' indicates that the metric is not evaluated.}
  \label{tab:completed_prefix_effect}
  \centering
  \footnotesize
  \setlength{\tabcolsep}{2pt}
  \renewcommand{\arraystretch}{0.92}
  \begin{tabular*}{\columnwidth}{@{\extracolsep{\fill}}lrr@{}}
    \toprule
    \textbf{Instruction} & \shortstack{\textbf{Gripper opening}\\\textbf{rate (\%)}} & \shortstack{\textbf{Place success}\\\textbf{rate (\%)}} \\
    \midrule
    Complete Multi-Step Plan & 6.00 & 6.00 \\
    Remaining Multi-Step Plan & 100.00 & 96.00 \\
    Atomic Skill: gripper open & 100.00 & --- \\
    \bottomrule
  \end{tabular*}
\end{table}

\paragraph{Takeaway 2.} \emph{Completing a skill does not ensure that the model stops executing it. Compositional generalization requires models to terminate completed skills so that subsequent skills can begin.}

\subsection{Unreliable Transitions Between Stages}
\label{sec:unreliable_transitions}

\begin{figure}[!htbp]
  \centering
  \captionsetup{skip=5pt}
  \includegraphics[width=0.65\linewidth,trim=10bp 6bp 5bp 12bp,clip]{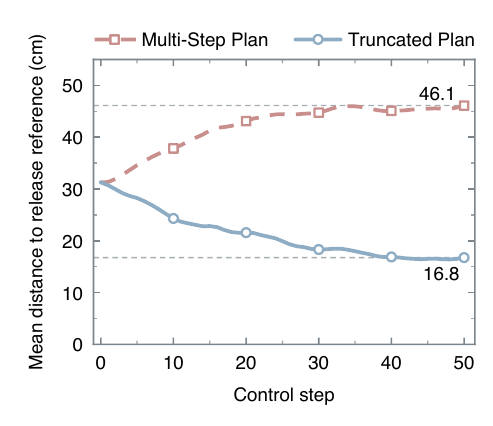}
  \caption{Influence of future stages on current actions across 100 CounterToCabinet instances. Curves show mean end-effector distance to the expert release position over the first 50 control steps.}
  \label{fig:future_plan_effect}
\end{figure}

\textbf{Diagnosis.} Adding future stages changes current actions. On 100 CounterToCabinet instances, we compare PlanMix (CF=22, Pick-only) under the complete multi-step plan and a truncated plan that removes all stages after gripper opening. Both inputs specify the same initial stages. Over the first 50 control steps, the mean distance to the release position in the demonstration decreases from 31.3 to 16.8~cm with the truncated plan, but increases to 46.1~cm with the complete plan (Fig.~\ref{fig:future_plan_effect}).

With limited composition coverage, current actions repeatedly co-occur with specific future goals. The model may therefore use future instructions to predict current actions. Research on causal confusion in behavioral cloning shows that policies can rely on such spurious correlations, making additional context harmful to control~\cite{dehaan2019causal}. CRAFT likewise argues that current actions should remain unchanged when only future skills are modified~\cite{yang2026craft}. This suggests a direct test: changing only a future instruction should not alter execution of the current stage.

\paragraph{Hypothesis 3: Future instructions prematurely influence current actions.}
We construct left (L) and right (R) plans for the same 100 CounterToCabinet instances, changing only the first movement stage after gripper opening. For move to point, we shift the target coordinates left or right; for move direction, we replace the direction word with left or right. All other instructions remain unchanged (\appref{sec:supp_future_instruction_intervention}). Both plans use the same PlanMix (CF=22, Pick-only) checkpoint, identical initial observations and robot states, and the same sampling noise during the first five control steps. The mean R$-$L displacement difference along the intervention axis increases from 2.38~mm at control step 1 to 21.47~mm at control step 5, with positive differences in all 100 instances at control step 5 (Table~\ref{tab:future_instruction_displacement}). Future instructions therefore affect current motion before their stage begins.

\begin{table}[htbp]
  \caption{Premature leakage from future stages into Stage 1 motion. We report mean R$-$L displacement differences along the left-right intervention axis at Control Steps 1 and 5.}
  \label{tab:future_instruction_displacement}
  \centering
  \footnotesize
  \setlength{\tabcolsep}{2pt}
  \renewcommand{\arraystretch}{0.92}
  \begin{tabular*}{\columnwidth}{@{\extracolsep{\fill}}lrrr@{}}
    \toprule
    \textbf{Perturbed future stage} & \textbf{Step 1 (mm)} & \textbf{Step 5 (mm)} & \textbf{Positive at Step 5} \\
    \midrule
    Move to Point & 2.07 & 19.06 & 78/78 \\
    Move Direction & 3.49 & 30.04 & 22/22 \\
    \midrule
    Overall & 2.38 & 21.47 & 100/100 \\
    \bottomrule
  \end{tabular*}
\end{table}

\paragraph{Takeaway 3.} \emph{Specifying skill order does not ensure that instructions take effect in that order. Compositional generalization requires models to determine which instruction should guide the current action, without being prematurely influenced by future stages.}

\paragraph{Mitigation strategies.} To address the failure to terminate completed skills identified in Sec.~\ref{sec:failure_to_terminate} and the premature influence of future instructions identified in Sec.~\ref{sec:unreliable_transitions}, we explore two approaches: \textbf{Stage Counterfactual Supervision (Stage-CF)} and \textbf{Hierarchical Execution (HE)}.

\begin{itemize}
  \item \textbf{Stage-CF:} We keep the current and preceding stage instructions unchanged and replace subsequent instructions with different movement or holding instructions. For frames sampled during the demonstrated movement, different plans with the same observation share the current movement’s expert action targets~\cite{yang2026craft}. From the movement’s end state, we execute each subsequent instruction to obtain its corresponding actions, retaining the completed stage in the training input. These two types of stage counterfactual samples teach the model to ignore future instructions during the current stage and respond to them once it ends. Each sample’s action supervision is restricted to a single atomic skill. Construction and training details are provided in \appref{sec:supp_stage_cf}.
  \item \textbf{HE:} We separate stage progression from action generation~\cite{belkhale2024rth,shi2025hirobot}. A high-level VLM reads the multi-step plan, current skill instruction, observations, and robot states, then autoregressively predicts whether to continue or advance and which atomic skill to execute. The low-level policy separately encodes only the selected skill instruction with current observations and robot states for the Action Expert to generate actions. Instructions from completed and future stages therefore do not directly enter low-level action generation. Architecture and training details are provided in \apprefrange{sec:supp_he_inference}{sec:supp_he_training}.
\end{itemize}

On 217 unseen Place instances, Stage-CF and HE improve success from 9.2\% for PlanMix (CF=22, Pick-only) to 35.0\% and 63.1\%, respectively. Per-task results are provided in \appref{sec:supp_mitigation_results}.

\section{Related Work}
\label{sec:related_work}

\textbf{Language-conditioned robot control.}
Recent VLAs such as $\pi_{0.5}$~\cite{black2025pi05} and Hi Robot~\cite{shi2025hirobot} predict high-level subtasks to guide low-level action generation. Steerable Policies~\cite{chen2026steerable} extends this interface with multi-granularity instructions specifying subtasks, movement directions, and spatial targets. These works provide interfaces for invoking and organizing robot skills. We investigate whether controllable atomic skills and learned plan execution can support autonomous execution of unseen skill combinations.

\textbf{Diagnosing failures in compositional generalization and instruction following.}
LIBERO-CF reveals that VLAs may follow visually familiar behaviors despite changes in instructions~\cite{fang2026liberocf}, while CAST improves instruction following through counterfactual language--action supervision~\cite{glossop2026cast}. Beyond individual instruction following, CRAFT transfers demonstrated skill supervision to undemonstrated combinations~\cite{yang2026craft}, and Diagnosing Compositional Generalization examines training coverage of action-relevant dependencies between instruction elements~\cite{wang2026diagnosing}. RoboCombine identifies a start state gap between independently trained skills and the handoff states encountered during sequential execution~\cite{zhang2026robocombine}. We further investigate autonomous recomposition by separately evaluating constituent skills and seen-plan execution as capability references. Through controlled experiments, we analyze how prior compositional experience, completed stages, and future instructions affect unseen-plan execution.

\textbf{Evaluating compositional generalization.}
CompoSuite recombines robots, objects, objectives, and obstacles to evaluate compositional transfer~\cite{mendez2022composuite}, while VIMA evaluates increasingly demanding levels of object and task generalization~\cite{jiang2023vima}. Our four-level framework first establishes atomic controllability, externally scheduled sequential execution, and autonomous execution of seen plans, then tests transfer to unseen combinations. By controlling atomic skill and multi-step plan supervision separately, it distinguishes execution difficulties already present on familiar compositions from failures to generalize to new ones.

\section{Conclusion}
\label{sec:conclusion}
In this paper, we introduced a four-level evaluation framework to investigate why vision-language-action models struggle to recombine learned skills into unseen multi-step tasks.
Our controlled experiments identify two key limitations underlying this gap. First, learning individual skills and a limited set of compositions does not necessarily establish transferable compositional capabilities, although previously acquired plan-execution abilities can persist through subsequent fine-tuning. Second, policies lack precise control over stage boundaries: completed stages continue to constrain subsequent actions, while future stages prematurely influence current behavior. Addressing these execution failures through stage counterfactual supervision and hierarchical execution improves unseen Place success from 9.2\% to 35.0\% and 63.1\%, respectively.
Our findings suggest that compositional generalization requires not only learning reusable skills, but also acquiring transferable knowledge of their composition and reliably controlling when each skill should take effect and terminate. We hope these findings inspire future research on the VLA.

{
    \small
    \bibliographystyle{ieeenat_fullname}
    \bibliography{main}
}

\twocolumn[%
  \centering
  \pdfbookmark{Appendix}{appendix-start}%
  {\Large\bfseries Appendix\par}%
  \bigskip
]
\addtocontents{toc}{\protect\setcounter{tocdepth}{2}}
\newcommand{\suppTableHeader}[1]{%
  \begin{tabular}[t]{@{}>{\bfseries}r@{}}#1\end{tabular}%
}

\appendix
\setcounter{table}{0}
\setcounter{figure}{0}
\setcounter{equation}{0}
\renewcommand{\theHtable}{supp.\arabic{table}}
\renewcommand{\theHfigure}{supp.\arabic{figure}}
\renewcommand{\theHequation}{supp.\arabic{equation}}
\renewcommand{\thetable}{S\arabic{table}}
\renewcommand{\thefigure}{S\arabic{figure}}
\renewcommand{\theequation}{S\arabic{equation}}
\setcounter{tocdepth}{2}
\tableofcontents
\section{Data and evaluation protocols}
\label{sec:supp_evaluation_details}

\subsection{Data and multi-granularity annotation}
\label{sec:supp_data_annotations}
\paragraph{Data sources.}
We use 1,939 human demonstrations from 18 pick-and-place task categories in the atomic-task subset of the RoboCasa365 v1.0 pretraining dataset. Table~\ref{tab:supp_source_task_counts} gives the number of demonstrations in each category.

\begin{table}[!htbp]
  \caption{Source demonstration counts for the 18 Pick-and-Place task categories.}
  \label{tab:supp_source_task_counts}
  \centering
  \small
  \begin{tabular*}{\columnwidth}{@{\extracolsep{\fill}}lr@{}}
    \toprule
    \textbf{Task} & \textbf{Trajectories} \\
    \midrule
    PickPlaceCabinetToCounter & 106 \\
    PickPlaceCounterToBlender & 106 \\
    PickPlaceCounterToCabinet & 108 \\
    PickPlaceCounterToDrawer & 107 \\
    PickPlaceCounterToMicrowave & 110 \\
    PickPlaceCounterToOven & 111 \\
    PickPlaceCounterToSink & 108 \\
    PickPlaceCounterToStandMixer & 107 \\
    PickPlaceCounterToStove & 108 \\
    PickPlaceCounterToToasterOven & 108 \\
    PickPlaceDrawerToCounter & 103 \\
    PickPlaceFridgeDrawerToShelf & 106 \\
    PickPlaceFridgeShelfToDrawer & 111 \\
    PickPlaceMicrowaveToCounter & 112 \\
    PickPlaceSinkToCounter & 108 \\
    PickPlaceStoveToCounter & 109 \\
    PickPlaceToasterOvenToCounter & 106 \\
    PickPlaceToasterToCounter & 105 \\
    \midrule
    \textbf{Total} & \textbf{1,939} \\
    \bottomrule
  \end{tabular*}
\end{table}

\paragraph{Multi-granularity annotation.}
We first locate gripper opening and closing events, then use motion decomposition and change-point refinement to determine stage boundaries. With these boundaries fixed, we use the vision-language model Qwen3.8-27B to annotate each stage with its Subtask and atomic skills using frames from the demonstration. We then extract parameters such as the end-effector target point, movement direction, and rotation angle from the recorded states. Concurrent skills in a stage share the same frame interval. Each interval is half-open, \([s,e)\), and aligns the skill instructions with the associated images, robot states, and actions. Appendix~\ref{sec:supp_instruction_templates} gives the instruction templates.

\paragraph{Annotation example.}
Table~\ref{tab:supp_annotation_example} shows the stage annotations for \texttt{PickPlaceCounterToCabinet}, episode 4. Appendix~\ref{sec:supp_instruction_templates} uses the same apple demonstration.

\begin{table}[!htbp]
  \caption{Stage annotations for the apple demonstration.}
  \label{tab:supp_annotation_example}
  \centering
  \small
  \setlength{\tabcolsep}{3pt}
  \begin{tabular}{@{}ll>{\raggedright\arraybackslash}p{0.56\columnwidth}@{}}
    \toprule
    \textbf{Subtask} & \textbf{Frames} & \textbf{Atomic skills} \\
    \midrule
    Pick & \([0,57)\) & Move to \([182,151]\). \\
    Pick & \([57,58)\) & Close the gripper. \\
    Pick & \([58,114)\) & Move to \([187,83]\) and simultaneously rotate the gripper upward by \(43^\circ\). \\
    Place & \([114,147)\) & Move the end effector forward. \\
    Place & \([147,148)\) & Open the gripper. \\
    Place & \([148,194)\) & Move to \([190,134]\). \\
    \bottomrule
  \end{tabular}
\end{table}
\subsection{Training coverage for unseen plans}
\label{sec:supp_unseen_plan_coverage}

\paragraph{Unseen Multi-Step Plans within a Subtask.}
For each held-out Pick plan structure, we exclude episodes containing that structure from all natural training pools. Models trained with counterfactual (CF) supervision may still use validated single-skill CF samples from those episodes. These samples provide Atomic Skill supervision only. Appendix~\ref{sec:supp_within_subtask_holdouts} describes the plan structures and evaluation sets.

\paragraph{Unseen Multi-Step Plans across Subtasks.}
In the Pick-only setting, Subtask and Multi-Step Plan supervision is restricted to Pick, while Atomic Skill and CF supervision is retained for both Pick and Place. We evaluate autonomous execution on 217 Place instances, as described in Appendix~\ref{sec:supp_across_subtask_place}.

\FloatBarrier

\subsection{Atomic Skill instruction templates}
\label{sec:supp_instruction_templates}
We render atomic skill instructions from the annotated skill types and parameters. Table~\ref{tab:atomic_skill_types} lists the seven templates.

\begin{table}[!htbp]
  \caption{Instruction templates for the seven atomic skill types. Terms in italics are replaced by their values.}
  \label{tab:atomic_skill_types}
  \centering
  \small
  \setlength{\tabcolsep}{4pt}
  \begin{tabular}{@{}>{\raggedright\arraybackslash}p{0.27\columnwidth}>{\raggedright\arraybackslash}p{\dimexpr0.73\columnwidth-2\tabcolsep\relax}@{}}
    \toprule
    \textbf{Type} & \textbf{Instruction template} \\
    \midrule
    Move to point & Move the end effector to \([x,y]\). \\
    \addlinespace[2pt]
    Move direction & Move the end effector \textit{direction}. \\
    \addlinespace[2pt]
    Gripper close & Close the gripper. \\
    \addlinespace[2pt]
    Gripper open & Open the gripper. \\
    \addlinespace[2pt]
    Rotate & Rotate the gripper \textit{direction} by \textit{angle} degrees. \newline Twist the gripper \textit{direction} by \textit{angle} degrees. \\
    \addlinespace[2pt]
    Base move & Move the mobile base \textit{direction} by \textit{distance} m. \\
    \addlinespace[2pt]
    Base rotate & Turn the mobile base \textit{left/right} by \textit{angle} degrees. \\
    \bottomrule
  \end{tabular}
\end{table}

For move to point, we project the demonstrated end-effector position at the end of the stage into the \(256\times256\) left-camera image. The coordinates \([x,y]\) are integers in \([0,255]\) measured from the upper-left corner. For move direction, the dominant displacement axis and its sign in the robot base frame at the start of the stage determine the direction (forward, backward, left, right, up, or down). Gripper rotation can change the approach direction, twist clockwise or counterclockwise, or combine both with the phrase \emph{while twisting it}. The base can move forward, backward, left, right, or diagonally relative to its frame at the start of the stage, with distances in meters. Base rotation is specified as a left or right turn. All rotation angles are in degrees.

To construct a Multi-Step Plan, we collect the stages of a single Subtask in temporal order. We join concurrent skill instructions within a stage with \emph{Simultaneously,} and successive stages with \emph{Then}. For example, one demonstration has the Task instruction \textquotedblleft Pick the apple from the counter and place it in the cabinet.\textquotedblright{} Its Place Subtask instruction is \textquotedblleft Place the apple in the cabinet.\textquotedblright{} The corresponding Multi-Step Plan is \textquotedblleft Move the end effector forward. Then open the gripper. Then move the end effector to [190, 134].\textquotedblright{} In the same demonstration, the last Pick stage reads \textquotedblleft Move the end effector to [187, 83]. Simultaneously, Rotate the gripper upward by 43 degrees.\textquotedblright{} This example uses the annotated move direction instruction for the first Place stage. Table~1 of the main paper illustrates the format with a move to point instruction at that stage.

\subsection{Atomic instruction following}
\label{sec:supp_instruction_metrics}
Each instruction branch starts from the same restored initial state and runs for eight control steps. Table~\ref{tab:atomic_skill_responsiveness} specifies the success criteria and aggregation rules. Move-to-point success measures movement toward the target rather than arrival at it; rotation success measures direction rather than attainment of the full requested angle.

\begin{table}[!htbp]
  \caption{Success criteria and aggregation rules for atomic instruction following.}
  \label{tab:atomic_skill_responsiveness}
  \centering
  \small
  \setlength{\tabcolsep}{4pt}
  \begin{tabular}{@{}>{\raggedright\arraybackslash}p{0.28\columnwidth}>{\raggedright\arraybackslash}p{\dimexpr0.72\columnwidth-2\tabcolsep\relax}@{}}
    \toprule
    \textbf{Operation} & \textbf{Metric definition} \\
    \midrule
    Move to point & A branch succeeds if the cosine similarity between the net end-effector displacement and the target direction exceeds 0.7 and the displacement magnitude exceeds 1~cm. We report the fraction of successful branches. \\
    \addlinespace
    Move direction & We evaluate the displacement direction in the initial base frame and report the fraction of initial states for which all six directional branches are correct. \\
    \addlinespace
    Gripper & An instruction is followed successfully if the gripper opening increases under an Open instruction or decreases under a Close instruction. We report the success rates for the two instructions separately. \\
    \addlinespace
    Rotate & We measure rotation in the initial end-effector local frame and report the fraction of valid branches with positive rotation in the instructed direction. \\
    \bottomrule
  \end{tabular}
\end{table}

\alignedcvprsubsection{Skill completion and Multi-Step Plan success criteria}
\label{sec:supp_completion_criteria}
\paragraph{Isolated skill completion (Level I).}
Each skill starts from its initial state in the demonstration and is executed independently. The first and second movement stages succeed if the minimum 3D distance from the end effector to the respective demonstration endpoint is at most 3~cm and 5~cm, respectively. Gripper close succeeds if the gripper aperture proxy is smaller after ten control steps than before execution. We compute this proxy as the sum of the absolute positions of the two gripper finger joints. An instance succeeds if all constituent skills pass independently.

\paragraph{Sequential execution under external scheduling (Level II).}
The stages execute in one rollout without resetting the environment between stages. After each control step during the first movement, the external scheduler measures the 3D distance from the end effector to the current object center. The movement succeeds and the scheduler advances to gripper close when this distance is at most the corresponding distance at the onset of gripper close in the demonstration for that instance. We apply the same aperture criterion by comparing the value immediately before the closing stage with the value after ten control steps counted from the start of that stage. If a second movement follows, the scheduler can advance to it before the observation window ends. The second movement succeeds if the end effector comes within 5~cm of its demonstration endpoint during that stage. An instance succeeds if all required stages pass in the same rollout.

\paragraph{Multi-Step Plan success.}
For autonomous Pick execution, the object must have stable contact with the gripper fingerpads at the end of the rollout, and its center must be at least 5~cm above its initial height. For Place execution, the object must be released, fully contained within the target region, and in stable contact with a supporting surface in that region.

\FloatBarrier

\subsection{Training and closed-loop execution settings}
\label{sec:supp_shared_settings}

\paragraph{Training settings.}
We use \(\pi_{0.5}\) as the base model. The policy receives images from three cameras, the robot state, and a language instruction. The base training configuration uses a global batch size of 256 and samples from each supervision source according to fixed quotas. The model predicts actions for the next 50 control steps, with 32 output dimensions per step. The first 12 dimensions are used for control in RoboCasa365. Appendix~\ref{sec:supp_training_variants} describes the training mixtures, and Appendix~\ref{sec:supp_checkpoint_selection} describes checkpoint selection.

\paragraph{Closed-loop execution.}
The policy predicts an action sequence from the current observation, robot state, and instruction. It executes the first few actions before predicting the next sequence from the updated observation and state. In isolated skill completion and sequential execution under external scheduling, the policy executes up to the first five actions of each predicted sequence. At Level II, when the external scheduler issues the next Atomic Skill instruction, the policy discards any unexecuted actions and immediately predicts a new sequence under that instruction. Because \(\pi_{0.5}\) samples noise for each predicted action sequence, rollouts can diverge from the same initial state. For Figure~4 and the cross-subtask Place comparisons, the three-seed summaries combine the original evaluation (inference seed 42) with paired runs on the same instances at seeds 43 and 44.

\section{Four-level evaluation details}
\label{sec:supp_layered_evaluation_details}

\subsection{Atomic counterfactual data construction}
\label{sec:supp_cf_construction}

\paragraph{Source frames and candidate instructions.}
For each frame sampled from an annotated Atomic Skill segment, we keep the demonstration images and robot state fixed while varying the instruction and its candidate actions. An alternative instruction can change a parameter, such as the target pixel in the left-camera image, or request a different skill. A single frame can yield several candidates, drawn from the seven Atomic Skill types in Appendix~\ref{sec:supp_instruction_templates}.

\paragraph{Simulation and validation.}
After restoring the simulator to the sampled frame, we replay the recorded actions to verify that they reproduce the demonstrated motion. Starting from the same state, we test the physical effect specified by the alternative instruction, such as movement in the requested direction or a change in gripper aperture. A matched rollout omits the candidate command from the target control channels. We retain the sample only when the requested effect is observed and the comparison confirms that the command contributes to it.

\paragraph{Training samples and action masks.}
Each retained sample pairs the original observation and robot state with an alternative instruction rendered using the templates in Appendix~\ref{sec:supp_instruction_templates}, along with the verified action sequence and its mask. The mask limits supervision to the verified control steps and the channels associated with the instructed skill. For example, move direction supervises end-effector translation, and gripper open supervises the gripper channel. Move to point, move direction, and gripper open supervise eight control steps. Gripper close, base move, and base rotate supervise one control step. Rotate supervises three to eight control steps, with four steps in most samples. The atomic CF dataset used to train SkillMix for the instruction-following experiments contains 30,705 verified samples. Appendix~\ref{sec:supp_training_variants} reports the number of CF samples per training batch for each configuration. Table~\ref{tab:supp_atomic_cf_examples} shows four examples.

\begin{table*}[!tbp]
  \centering
  \caption{Examples of verified atomic CF training samples.}
  \label{tab:supp_atomic_cf_examples}
  \small
  \setlength{\tabcolsep}{4pt}
  \begin{tabular}{@{}>{\raggedright\arraybackslash}p{0.33\textwidth}>{\raggedright\arraybackslash}p{0.25\textwidth}>{\raggedright\arraybackslash}p{0.26\textwidth}r@{}}
    \toprule
    \textbf{Source demonstration (episode, frame)} & \textbf{Demonstrated skills at the source frame} & \textbf{Counterfactual training instruction} & \suppTableHeader{Supervised\\control steps} \\
    \midrule
    PickPlaceCounterToCabinet (95, 0) & Move to \([136,154]\) while rotating the gripper & Move the end effector to [159, 65]. & 8 \\
    PickPlaceCounterToStandMixer (14, 60) & Move the end effector down & Move the end effector right. & 8 \\
    PickPlaceCounterToSink (86, 45) & Move the end effector down & Rotate the gripper right by 30 degrees. & 4 \\
    PickPlaceFridgeDrawerToShelf (93, 107) & Move the end effector up while rotating the gripper & Open the gripper. & 8 \\
    \bottomrule
  \end{tabular}
\end{table*}

\subsection{Model variants and training mixtures}
\label{sec:supp_training_variants}

Table~\ref{tab:supp_training_mixtures} reports the number of samples from each supervision source in a global training batch of 256.

\begin{table}[!htbp]
  \centering
  \caption{Training mixtures by supervision source. The Atomic Skill column counts samples from natural demonstrations.}
  \label{tab:supp_training_mixtures}
  \footnotesize
  \setlength{\tabcolsep}{1.7pt}
  \begin{tabular*}{\columnwidth}{@{\extracolsep{\fill}}lrrrrr@{}}
    \toprule
    \textbf{Model} & \textbf{Task} & \textbf{Subtask} &
      \suppTableHeader{Atomic\\Skill} &
      \suppTableHeader{Multi-Step\\Plan} & \textbf{CF} \\
    \midrule
    TaskOnly & 256 & 0 & 0 & 0 & 0 \\
    SkillMix & 85 & 85 & 86 & 0 & 0 \\
    SkillMix (CF=\(n\)) & 85 & 85 & \(86-n\) & 0 & \(n\) \\
    PlanMix & 85 & 85 & \(\approx 43\) & \(\approx 43\) & 0 \\
    PlanMix (CF=22) & 85 & 85 & 21 & 43 & 22 \\
    \shortstack[l]{PlanMix\\(CF=22, Pick-only)} & 0 & \shortstack[r]{32\\(Pick)} & \shortstack[r]{53 (Pick)\\+ 53 (Place)} & \shortstack[r]{96\\(Pick)} & 22 \\
    \bottomrule
  \end{tabular*}
\end{table}

For SkillMix (CF=\(n\)), \(n\in\{8,16,22,32,43\}\), and each CF sample replaces one Atomic Skill sample from a natural demonstration. PlanMix allocates 86 samples per batch to Atomic Skill and Multi-Step Plan supervision combined. The two sources account for roughly half each, with counts varying by batch.

\subsection{Pick set and isolated skill completion}
\label{sec:supp_pick_independent_completion}
We use the same 58 Pick instances for isolated skill completion in Level I, sequential execution under external scheduling in Level II, and autonomous execution in Level III. In 27 instances, the end effector moves to a target and then closes the gripper. The other 31 instances include a second movement after gripper closing. In one demonstration, the three instructions are \textquotedblleft Move the end effector to [122, 153]\textquotedblright, \textquotedblleft Close the gripper\textquotedblright, and \textquotedblleft Move the end effector to [119, 146]\textquotedblright, in that order. In Table~\ref{tab:supp_independent_skill_completion}, the second movement completion rate uses the 31 instances that include it. The other rates use all 58 instances.

Appendix~\ref{sec:supp_completion_criteria} defines the success criteria.

\begin{table}[!hb]
  \caption{Isolated skill completion rates (\%). All is the percentage of instances in which every constituent skill succeeds independently. For each model, we select the checkpoint with the highest All rate and use it for every metric in that row (Appendix~\ref{sec:supp_checkpoint_selection}).}
  \label{tab:supp_independent_skill_completion}
  \centering
  \small
  \setlength{\tabcolsep}{2.5pt}
  \begin{tabular*}{\columnwidth}{@{\extracolsep{\fill}}lrrrr@{}}
    \toprule
    \textbf{Model} & \suppTableHeader{First\\movement} & \suppTableHeader{Gripper\\close} & \suppTableHeader{Second\\movement} & \textbf{All} \\
    \midrule
    TaskOnly & 70.70 & 100.00 & 67.70 & 62.10 \\
    SkillMix & 81.00 & 100.00 & 64.50 & 63.80 \\
    SkillMix (CF=16) & 89.70 & 100.00 & 83.90 & 82.80 \\
    SkillMix (CF=22) & 91.40 & 100.00 & 87.10 & 86.20 \\
    PlanMix & 79.30 & 100.00 & 51.60 & 58.60 \\
    PlanMix (CF=22) & 91.40 & 100.00 & 74.20 & 79.30 \\
    \shortstack[l]{PlanMix\\(CF=22, Pick-only)} & 89.70 & 100.00 & 83.90 & 82.80 \\
    \bottomrule
  \end{tabular*}
\end{table}

\subsection{Checkpoint selection}
\label{sec:supp_checkpoint_selection}

\textbf{Selection on the reported evaluation sets.} For each comparison below, we select among the checkpoints evaluated on the corresponding set using the specified metric.

\textbf{Four-level overview and instruction following.} In Figure~1, we select the best-performing checkpoint separately for each model and evaluation level. In Figure~3, we select separately for each model and each metric of atomic instruction following from checkpoints at 5,000, 10,000, 15,000, 20,000, 25,000, and 29,999 training updates. Ties in Figure~3 are resolved in favor of the earliest checkpoint.

\textbf{Paired checkpoint selection for isolated and sequential execution.} For Table~3 and Table~\ref{tab:supp_independent_skill_completion}, we select the checkpoint with the highest isolated all-skill completion rate for each model. We use that checkpoint to report per-skill completion rates, sequential completion, and conditional success \(S_{B\mid A}\). Level II in Figure~1 uses the checkpoint with the highest sequential completion rate. For example, PlanMix (CF=22, Pick-only) uses the 20k checkpoint for Level II in Figure~1 and the 5k checkpoint in Table~3.

\textbf{Autonomous execution and within-subtask evaluation.} In Table~4, we select each model's best checkpoint separately for Subtask and Multi-Step Plan inputs. For each model and holdout setting in Table~5, we select checkpoints separately for seen and unseen structures by maximizing success on the corresponding evaluation set.

\textbf{Cross-subtask Place evaluation.} For Table~6 and Table~\ref{tab:supp_mitigation_results}, we select one checkpoint per model by maximizing overall success across all 217 Place instances among checkpoints evaluated on that set at the time of the original comparison. We use that same checkpoint for all 11 task types and the overall result. The selected training steps are listed in Appendix~\ref{sec:supp_across_subtask_place}.

\begin{table}[!htbp]
  \caption{Success rates (\%) across all four levels at the Table~6 checkpoints and an additional Pick-only checkpoint at 5k.}
  \label{tab:supp_fixed_checkpoints}
  \centering
  \small
  \setlength{\tabcolsep}{2pt}
  \begin{tabular*}{\columnwidth}{@{\extracolsep{\fill}}lrrrrr@{}}
    \toprule
    Model & Updates & I & II & III & IV \\
    \midrule
    PlanMix (CF=22) & 10k & 75.9 & 60.3 & 81.0 & 85.3 \\
    PlanMix (CF=22, Pick-only) & 25k & 82.8 & 69.0 & 75.9 & 9.2 \\
    PlanMix (CF=22, Pick-only) & 5k & 82.8 & 60.3 & 62.1 & 6.5 \\
    \bottomrule
  \end{tabular*}
\end{table}

At 25k, the Pick-only model completes all skills in isolation on 82.8\% of Pick instances and executes seen Pick plans autonomously on 75.9\% (Table~\ref{tab:supp_fixed_checkpoints}). The same checkpoint succeeds on only 9.2\% of unseen Place plans.

\alignedcvprsubsection{Sequential and autonomous execution protocols}
\label{sec:supp_sequential_autonomous_protocols}

\textbf{Sequential execution under external scheduling (Level II).}
Each instance starts from the initial Pick state in the demonstration. The external scheduler provides one Atomic Skill instruction at a time, and the environment state carries over between stages. The first movement has a budget of 200 control steps. If it meets the transition criterion in Appendix~\ref{sec:supp_completion_criteria}, the scheduler advances to gripper close. For two-stage instances, the policy executes ten control steps under the gripper close instruction, for a total budget of 210 control steps. For three-stage instances, the scheduler advances to the second movement after one control step under the gripper close instruction. The second movement has a budget of 200 control steps, for a total of 401. In both cases, we assess gripper closure after ten control steps counted from the onset of the gripper close stage. An instance fails if the first movement does not meet the transition criterion within its budget.

\textbf{Autonomous execution of seen Pick plans (Level III).}
We evaluate the same Pick instances with two input types. A Subtask instruction specifies the Pick goal, and a Multi-Step Plan specifies the ordered skill instructions. In each rollout, the input stays fixed and the policy coordinates execution autonomously. Two-stage instances have a budget of 201 control steps, and three-stage instances have a budget of 401. We assess Pick success at the end of the rollout using the criterion in Appendix~\ref{sec:supp_completion_criteria}.

\subsection{Unseen Multi-Step Plans within a Subtask}
\label{sec:supp_within_subtask_holdouts}
\textbf{Pick plan structures.} We define each plan structure by the Atomic Skill types in each stage and the order of the stages. Table~\ref{tab:supp_pick_holdout_structures} shows the two unseen structures and the seen structure used as a reference in Table~5. Target coordinates and rotation angles vary by instance.

\begin{table*}[!btp]
  \centering
  \caption{Pick plan structures in the within-subtask evaluation. A plus sign indicates concurrent execution within a stage.}
  \label{tab:supp_pick_holdout_structures}
  \small
  \setlength{\tabcolsep}{4pt}
  \begin{tabular}{@{}l*{5}{>{\raggedright\arraybackslash}p{0.118\textwidth}}r@{}}
    \toprule
    \textbf{Pick plan structure} & \textbf{Stage 1} & \textbf{Stage 2} & \textbf{Stage 3} & \textbf{Stage 4} & \textbf{Stage 5} & \textbf{Instances} \\
    \midrule
    Seen three-stage structure & Move to point & Gripper close & Move to point + Rotate & --- & --- & 33 \\
    Unseen three-stage structure & Move to point + Rotate & Gripper close & Move to point & --- & --- & 33 \\
    Unseen five-stage structure & Move to point & Move to point + Rotate & Move to point & Gripper close & Move to point & 61 \\
    \bottomrule
  \end{tabular}
\end{table*}

\textbf{Training exclusions.} We train PlanMix and PlanMix (CF=22) under the exclusions in Appendix~\ref{sec:supp_unseen_plan_coverage}, holding out either the three-stage or the five-stage Pick plan structure. The remaining training data cover the constituent Atomic Skills and the seen three-stage structure.

\textbf{Evaluation sets.} The seen and unseen three-stage structures each use 33 PickPlaceCounterToCabinet instances. After validating the instances through expert replay, we evaluate their first three Pick stages. The unseen five-stage structure uses 61 demonstrations excluded from the natural training pools. For each instance, we restore the demonstration state at the start of the target segment and provide only the Multi-Step Plan for that segment. The seen three-stage set serves as the reference for both settings and contains different instances from the unseen five-stage set.

\subsection{Level IV: Cross-subtask Place evaluation}
\label{sec:supp_across_subtask_place}

\textbf{Evaluation set.} We began with 100 CounterToCabinet instances. To limit variation in plan structure, we prioritized other Place tasks whose Multi-Step Plans resembled those in CounterToCabinet. This narrowed the pool of eligible tasks. With a target of roughly 200 closed-loop evaluations, we added 117 instances from 10 task types, bringing the total to 217 across 11 types (Table~\ref{tab:supp_mitigation_results}).

\textbf{Execution and scoring.} Each rollout starts from a restored demonstration state in which the robot is holding the object. The model receives the complete Place Multi-Step Plan and executes it autonomously for at most 600 control steps. A rollout succeeds if the model commands gripper opening, the object is released, and the object is supported in the target region after release. The overall success rate in Table~6 of the main paper is the fraction of successful instances among all 217 instances.

\textbf{Checkpoints.} PlanMix (CF=22, Pick-only) and PlanMix (CF=22) use checkpoints at 25k and 10k training updates, respectively. Stage-CF and HE each use a checkpoint at 5k updates. The two-stage model is trained for 15k updates with Pick and Place plans, followed by 5k updates with the Pick-only recipe. Appendix~\ref{sec:supp_checkpoint_selection} describes the checkpoint selection rules.

\textbf{Task-level macro-average.} CounterToCabinet accounts for 100 of the 217 instances in Table~6. Using the same checkpoints, Table~\ref{tab:supp_place_macro_average} gives each task type equal weight and reports the mean success rate both with and without CounterToCabinet.

\begin{table}[!htbp]
  \caption{Place success rates (\%) by aggregation. \(N\) is the number of instances.}
  \label{tab:supp_place_macro_average}
  \centering
  \footnotesize
  \setlength{\tabcolsep}{2pt}
  \begin{tabular*}{\columnwidth}{@{\extracolsep{\fill}}>{\raggedright\arraybackslash}p{0.33\columnwidth}rrrr@{}}
    \toprule
    \textbf{Aggregation} & \textbf{Types} & \(N\) & \suppTableHeader{PlanMix\\(CF=22, Pick-only)} & \suppTableHeader{PlanMix\\(CF=22)} \\
    \midrule
    All instances (Table~6) & 11 & 217 & 9.2 & 85.3 \\
    All types (macro) & 11 & 217 & 15.5 & 76.3 \\
    Without \mbox{CounterToCabinet} (macro) & 10 & 117 & 17.0 & 74.5 \\
    \bottomrule
  \end{tabular*}
\end{table}

Of the ten remaining task types, PlanMix (CF=22, Pick-only) trails PlanMix (CF=22) on nine and ties on one. Averaged over the three inference seeds, their macro-averages are 13.41\% and 76.29\% across all 11 task types, and 14.65\% and 74.52\% across the ten remaining types. Table~\ref{tab:supp_place_seed_replication} gives the overall success rates for each seed.

\suppressfloats[t]
\begin{table}[htbp]
  \caption{Place success on the 217 instances for three inference seeds. The final row gives the mean (\%) and sample standard deviation (percentage points) across seeds. The gap is PlanMix (CF=22) minus PlanMix (CF=22, Pick-only), in percentage points.}
  \label{tab:supp_place_seed_replication}
  \centering
  \small
  \setlength{\tabcolsep}{1.5pt}
  \begin{tabular*}{\columnwidth}{@{\extracolsep{\fill}}lrrr@{}}
    \toprule
    \textbf{Seed} & \suppTableHeader{PlanMix\\(CF=22, Pick-only)} & \suppTableHeader{PlanMix\\(CF=22)} & \textbf{Gap} \\
    \midrule
    42 & 20/217 & 185/217 & 76.04 \\
    43 & 14/217 & 185/217 & 78.80 \\
    44 & 17/217 & 185/217 & 77.42 \\
    \midrule
    Mean \(\pm\) SD & \(7.83\pm1.38\) & \(85.25\pm0.00\) & \(77.42\pm1.38\) \\
    \bottomrule
  \end{tabular*}
\end{table}

\section{Controlled Diagnostic Experiments}
\label{sec:supp_diagnostic_experiments}

\subsection{Two-Stage Training Protocol}
\label{sec:supp_two_stage_training}

We initialize the second stage from the 15k checkpoint of PlanMix (CF=22), which was trained with both Pick and Place multi-step plans. We load the model parameters, initialize a fresh optimizer, and restart the training step counter. The second stage uses the Pick-only training mixture in Appendix~\ref{sec:supp_training_variants}.

We evaluate the checkpoint after 5k additional updates on the 217 Place instances described in Appendix~\ref{sec:supp_across_subtask_place}. The two-stage model succeeds on 186 of 217 instances (85.7\%). PlanMix (CF=22, Pick-only), trained directly from the base model and evaluated at 25k updates, succeeds on 20 of 217 instances (9.2\%). Across the three seeds, the same two-stage checkpoint succeeds on 186, 184, and 184 of the 217 instances, respectively (\(85.10\pm0.53\)\%, mean \(\pm\) sample standard deviation). It exceeds the Pick-only baseline at every seed, by an average of 77.27 percentage points (Table~\ref{tab:supp_place_seed_replication}).

\subsection{Removing a Completed Stage}
\label{sec:supp_completed_prefix_intervention}

The single-stage movement diagnostic in Sec.~4.2 uses PlanMix (CF=22, Pick-only). We count an opening command only when the model's action is executed in the simulator. Over the full rollout, 175 of 217 instances contain at least one gripper-opening command.

For the boundary intervention, all three inputs use the same instruction-augmented model described in Sec.~4.2. This model differs from the main Pick-only model in the scope of its Subtask supervision. We sample 50 of the 100 CounterToCabinet instances using a fixed random seed and restore each demonstration at the start of the gripper open stage, immediately before the first opening action. All restored states pass the simulator's grasp check. We reconstruct the gripper controller state from the commands preceding the boundary and use identical initial camera images and robot state for all three inputs.

The \textbf{Complete Multi-Step Plan} retains the completed movement and all subsequent instructions. The \textbf{Remaining Multi-Step Plan} begins with gripper opening and retains every instruction from that stage onward. The standalone input is \textbf{``Open the gripper.''} For example, one complete plan begins with ``Move the end effector to [185, 48] while keeping the gripper closed,'' followed by gripper opening and two movement stages.

Each branch runs for 401 control steps. The policy predicts 50 actions at a time, executes up to the first five, and then predicts again from the updated observations. The three branches use the same sampling noise at each prediction. We record an opening response when the gripper channel of an executed action commands opening within the first eight control steps. For the two plan inputs, we also check whether the object is released into the cabinet and supported there during the rollout.

Table~\ref{tab:supp_completed_stage_outcomes} combines the original seed-42 rollouts from Table~7 with 300 additional rollouts from the same 50 boundary states at seeds 43 and 44 (450 total). Removing the completed stage raises the opening-command rate by 94 percentage points at every seed and Place success by 90, 92, and 90 percentage points, respectively.

\begin{table}[!htbp]
  \caption{Completed-stage intervention on the same 50 CounterToCabinet instances across three inference seeds. Values are means (\%) $\pm$ sample standard deviations (percentage points). We measure opening commands and aperture increases of at least 1~mm within eight control steps. A dash indicates that Place success is not evaluated.}
  \label{tab:supp_completed_stage_outcomes}
  \centering
  \small
  \setlength{\tabcolsep}{3pt}
  \begin{tabular*}{\columnwidth}{@{\extracolsep{\fill}}lrrr@{}}
    \toprule
    \textbf{Input} & \suppTableHeader{Opening\\command} & \suppTableHeader{Aperture\\increase} & \suppTableHeader{Place\\success} \\
    \midrule
    \shortstack[l]{Complete\\Multi-Step Plan} & $6.0\pm0.0$ & $6.0\pm0.0$ & $6.0\pm0.0$ \\
    \addlinespace[8pt]
    \shortstack[l]{Remaining\\Multi-Step Plan} & $100.0\pm0.0$ & $83.3\pm1.2$ & $96.7\pm1.2$ \\
    \addlinespace[8pt]
    \shortstack[l]{Atomic Skill:\\gripper open} & $100.0\pm0.0$ & $88.0\pm0.0$ & --- \\
    \bottomrule
  \end{tabular*}
\end{table}

In the original rollouts (seed 42), the policy completes all remaining stages in order in 7 of 50 instances with the complete plan and 5 of 50 with the remaining plan.
Place success is recorded once the object is released and supported inside the cabinet. To complete the remaining stages, the gripper must open and the end effector must then come within 3~cm of each subsequent movement endpoint in the demonstration, in order. With the remaining plan, 48 of 50 instances achieve Place success, and 5 of those 48 also complete all remaining stages.

\subsection{Removing Future Stages}
\label{sec:supp_truncated_plan_trajectories}

We evaluate PlanMix (CF=22, Pick-only) on 100 CounterToCabinet instances. For each instance, we compare the complete multi-step plan with a truncated plan that retains gripper opening and all preceding stages. The two rollouts share the same starting state and execution settings. The truncated plan contains two stages in 67 instances and three stages in 33 instances. For example, ``Move the end effector forward. Then open the gripper. Then move the end effector to [187, 119].'' becomes ``Move the end effector forward. Then open the gripper.''

We take the end-effector position at the start of the demonstrated gripper open stage as the reference for each instance. At control step \(t\), we compute the three-dimensional Euclidean distance from the executed end-effector position to this reference in world coordinates. Control step 0 denotes the restored initial state. We compute the distance separately for each instance and then average the 100 distances with equal weight at each control step from 0 to 50. Both plans start at a mean distance of 31.29~cm. At control step 50, the mean is 16.76~cm with the truncated plan and 46.11~cm with the complete plan.

Alongside the 200 original rollouts, we evaluated both plans on the same 100 instances at seeds 43 and 44 (400 additional rollouts). In each additional pair, the two plans shared the initial simulator state and the noise sampled at each prediction. At every seed, the mean distance to the demonstrated release position increased under the complete plan and decreased under the truncated plan. At control step 50, the end effector was \(29.88\pm0.71\)~cm farther from that position under the complete plan (mean paired difference \(\pm\) sample standard deviation across seeds, Table~\ref{tab:supp_truncated_plan_seeds}).

\begin{table}[!htbp]
  \caption{Mean end-effector distance to the demonstrated release position (cm) across three inference seeds. Each row averages the same 100 CounterToCabinet instances. The difference at control step 50 is complete minus truncated.}
  \label{tab:supp_truncated_plan_seeds}
  \centering
  \small
  \setlength{\tabcolsep}{3pt}
  \begin{tabular*}{\columnwidth}{@{\extracolsep{\fill}}lrrrr@{}}
    \toprule
    & & \multicolumn{3}{c@{}}{\textbf{Control step 50}} \\
    \cmidrule(l){3-5}
    \textbf{Seed} & \suppTableHeader{Initial\\(both plans)} & \textbf{Complete} & \textbf{Truncated} & \textbf{Difference} \\
    \midrule
    42 & 31.29 & 46.11 & 16.76 & 29.35 \\
    43 & 31.29 & 49.36 & 18.68 & 30.68 \\
    44 & 31.29 & 46.77 & 17.17 & 29.60 \\
    \bottomrule
  \end{tabular*}
\end{table}

\subsection{Changing a Future Movement Instruction}
\label{sec:supp_future_instruction_intervention}

We use the same 100 instances as in Appendix~\ref{sec:supp_truncated_plan_trajectories}. All three branches use the same PlanMix (CF=22, Pick-only) model. For each instance, we retain the original plan \(O\) and construct left and right variants \(L\) and \(R\) by editing only the first movement instruction after gripper opening.

For \textbf{move to point} (78 instances), we offset the original three-dimensional target symmetrically along the robot base's lateral axis at the start of Place. We then project each target into the left camera view, using the same coordinate convention as the original instruction. The offsets are 15~cm per side for 70 instances, 10~cm for seven, and 7.5~cm for one. We check that the coordinates are valid and distinct, and check position reachability and continuation to any unchanged later stages using joint-limited kinematics. In one instance, the original target [187, 119] becomes [144, 123] in \(L\) and [228, 115] in \(R\).

For \textbf{move direction} (22 instances), we replace only the direction word. For example, ``Move the end effector backward'' becomes ``Move the end effector left'' or ``Move the end effector right.'' The lateral axis is defined in the robot base frame at the demonstrated start of the edited stage. The kinematic check uses the demonstrated displacement magnitude as a reference, with a shorter reference displacement in one instance. The instruction itself specifies only the direction.

\textbf{We run three random seeds per instance (42, 43, and 44).} For a given instance and seed, \(O\), \(L\), and \(R\) use identical initial observations, robot and controller states, and the same sampled noise tensor. Each branch predicts one action sequence and executes its first five control steps. In the demonstrations, the edited stage begins after this measurement window in all 100 instances.

Let \(\mathbf{p}_{i,s,t}^{b}\) be the end-effector position in world coordinates for instance \(i\), seed \(s\), and branch \(b\) after \(t\) control steps. Let \(\hat{\mathbf{u}}_i\) be the unit intervention axis pointing from left to right. We measure the projected displacement difference as
\begin{equation}
  \begin{aligned}
  \Delta_{i,s}(t) = \bigl[&
    (\mathbf{p}_{i,s,t}^{R} - \mathbf{p}_{i,s,0}^{R}) \\
    &- (\mathbf{p}_{i,s,t}^{L} - \mathbf{p}_{i,s,0}^{L})
  \bigr]^\top \hat{\mathbf{u}}_i.
  \end{aligned}
  \label{eq:supp_future_instruction_displacement}
\end{equation}
We convert \(\Delta\) to millimeters, average over the three seeds within each instance, and then average instances with equal weight. A positive value indicates that the difference in motion follows the direction of the intervention. The overall mean is 2.38~mm at control step 1 and 21.47~mm at control step 5. At control step 5, the seed-averaged difference is positive in all 78 move-to-point instances and all 22 move-direction instances. At control step 5, the means for seeds 42, 43, and 44 are 19.51, 22.90, and 22.01~mm, with positive differences in 98, 100, and 99 of the 100 instances, respectively.

\section{Mitigation methods and additional results}
\label{sec:supp_mitigation_methods}

\subsection{Stage counterfactual supervision}
\label{sec:supp_stage_cf}

\textbf{Source demonstrations and alternative instructions.} We select movement stages from the Place portions of training demonstrations. During the selected movement, the robot holds an object with the gripper closed. The next annotated stage is gripper opening. We keep the stage instructions from the start of Place through the selected movement and append one alternative instruction. This instruction asks the robot to hold position, move in one of six directions, or move to a nearby point while keeping the gripper closed. The original gripper-opening instruction is used only to select source segments.

\textbf{Samples before movement completion.} We sample demonstration observations 20, 10, or 5 control steps before the movement ends, whenever those observations fall within the stage. At each frame, we pair the same camera images and robot state with multiple plans that differ only in the subsequent instruction. All plans use the same remaining expert actions from the current movement as supervision.

\textbf{Samples at the movement end state.} We restore the simulator to the demonstration state at the end of the movement and execute each alternative instruction independently from that state. The input plan retains the completed movement, and each sample uses the actions executed for its subsequent instruction as supervision. We retain branches that pass local checks for grasp retention and the requested motion. For move to point, we project a nearby 3D target into the left camera image. We require the end effector to reach within 1.5~cm and 3 pixels of the target and settle for five control steps. We also check bilateral finger contact, object drift relative to the gripper, base drift, and unsafe contacts. Each sample supervises actions from a single atomic skill. We mask unused time steps and action dimensions in the \(50\times32\) action target.

\textbf{Example.} In a CabinetToCounter demonstration, the current stage is move to point. We construct two plans with different successors, hold position and move to point. At frame 140, both plans supervise the same ten remaining expert actions of the current stage. At frame 150, the current stage has ended. The same two plans now supervise the actions executed in the simulator for their respective successors: ten control steps of holding position and nineteen of moving to the alternative target.

\textbf{Dataset and training.} The training pool contains 13,449 samples from before movement completion and 4,463 samples from movement end states, drawn from 956 demonstrations. Each batch contains 48 Pick Multi-Step Plan samples, 32 Pick Subtask samples, 53 Pick atomic skill samples, 53 Place atomic skill samples, 22 atomic counterfactual samples, and 24 samples of each of the two stage counterfactual types. For each type, we sample 24 distinct groups, each defined by a shared observation and robot state, and draw one instruction variant per group. Stage-CF is initialized from the \(\pi_{0.5}\) base model. We evaluate the checkpoint at 5k training updates for the Place comparison (Appendix~\ref{sec:supp_across_subtask_place}).

\alignedcvprsubsection{Hierarchical execution: architecture and inference}
\label{sec:supp_he_inference}

\textbf{High-level stage selection.} Both levels run within a single \(\pi_{0.5}\) model, using its VLM for stage selection and its Action Expert for action generation. At the start of a rollout, the controller sets \texttt{CURRENT} to the first stage of the supplied Multi-Step Plan. At each inference call, the high-level VLM reads the numbered plan, the current stage number and instruction, and the current camera images and robot state. Its autoregressive output contains two fields. \texttt{DECISION} specifies \texttt{CONTINUE} or \texttt{ADVANCE}, and \texttt{EXECUTE} gives the selected stage number and its full instruction as written in the plan. When the VLM judges that the final stage is complete, it outputs \texttt{END} in the \texttt{EXECUTE} field. The progress prediction provides auxiliary supervision during training (Appendix~\ref{sec:supp_he_training}).

\textbf{Validating the selected stage.} Before passing an instruction to the low-level policy, the controller checks the transition selected by the VLM. A \texttt{CONTINUE} decision must select the current stage, and \texttt{ADVANCE} must select the next stage or return \texttt{END} at the final stage. For a selected stage, both its number and its instruction must match the plan. The controller allows a transition out of a gripper open or gripper close stage only after the robot has executed at least one corresponding gripper command. An invalid output ends the rollout.

\begin{figure}[!htbp]
  \centering
  \includegraphics[width=\linewidth]{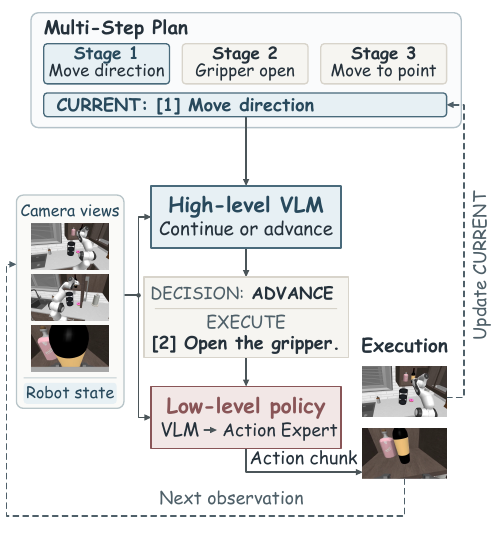}
  \caption{Hierarchical Execution at inference, illustrated by the transition from movement to gripper opening. Dashed arrows show feedback after action execution.}
  \label{fig:supp_he_architecture}
\end{figure}

In Figure~\ref{fig:supp_he_architecture}, the high-level VLM advances from Stage~1 to Stage~2, and the low-level policy receives the selected instruction, \texttt{Open the gripper.}

\textbf{Low-level action generation.} The low-level policy receives the selected atomic skill instruction, the current camera images, and the robot state. The high- and low-level policies share the vision encoder and VLM parameters and encode their inputs separately. The Action Expert predicts a chunk of 50 actions from the low-level encoding.

\textbf{Execution and feedback.} The robot executes the portion of each action chunk specified by the evaluation setting. After confirming execution, the controller records the selected stage as \texttt{CURRENT}. The next high-level query uses the updated stage, new images, and robot state.

\alignedcvprsubsection{Hierarchical execution: labels and training objectives}
\label{sec:supp_he_training}

\textbf{Training examples.} We reuse the stage boundaries, stage order, atomic skill instructions, images, robot states, and actions from the annotated demonstrations. To provide more observations near stage transitions, we retain the existing training frames and add observations at the stage start, approximately one-quarter, one-half, and three-quarters through the stage, and near its end. We use the end frame when it exists in the demonstration. For high-level training, the input contains either a complete Pick Multi-Step Plan, a contiguous segment of a Pick plan, or a standalone atomic skill instruction from Pick or Place. In each case, \texttt{CURRENT} identifies the stage associated with the observation.

\textbf{Stage decision and selection labels.} Let \([s,e)\) be the annotated action interval of the current stage and \(t\) the observation frame. For \(s\leq t<e\), the target is \texttt{DECISION: CONTINUE}, and \texttt{EXECUTE} contains the current stage number and its full instruction. At \(t=e\), the target is \texttt{DECISION: ADVANCE}. Given a plan, \texttt{EXECUTE} contains the next stage number and instruction, or \texttt{END} when the current stage is the final stage of the supplied plan. For a standalone instruction at \(t=e\), the token loss applies only to \texttt{DECISION}. The \texttt{EXECUTE} field and end-of-sequence token are masked because the input does not specify a successor.

For example, in a CabinetToCounter Pick demonstration, the first stage combines movement and rotation over frames \([0,64)\), followed by gripper closing. At frame 63, the high-level target is \texttt{CONTINUE} with Stage~1, and the action target contains the one remaining expert action. At frame 64, the high-level target is \texttt{ADVANCE} with Stage~2, and the sample has no action target. If the supplied plan ends with Stage~1, the \texttt{EXECUTE} target at frame 64 is \texttt{END}.

\textbf{Progress supervision.} The high-level VLM predicts progress from the encoded input before generating \texttt{DECISION} and \texttt{EXECUTE}. For stages spanning at least three control steps, the target is
\begin{equation}
  p_t = \frac{t-s}{e-s}.
  \label{eq:supp_he_progress_target}
\end{equation}
We supervise the absolute prediction with a squared-error loss. For two observations \(t_i<t_j\) within the same stage, we also use a squared hinge loss that encourages the predicted progress to increase by at least \(0.5(p_{t_j}-p_{t_i})\). The two observations are encoded separately. As described in Appendix~\ref{sec:supp_he_inference}, stage progression at inference uses the generated \texttt{DECISION} and \texttt{EXECUTE} fields.

\textbf{Action supervision.} The low-level policy is trained on the annotated current atomic skill instruction together with the images and robot state, including when the high-level input contains a plan. We supervise at most \(\min(50,e-t)\) expert actions from the current stage and mask the rest of the predicted chunk. An observation at \(t=e\) provides supervision for stage selection and progress, with the action loss masked. Atomic counterfactual samples contribute only to the action loss using their existing action masks.

\textbf{Training objective.} We jointly optimize autoregressive token prediction, progress estimation, and action generation through the loss
\begin{equation}
  \mathcal{L}
    = \mathcal{L}_{\mathrm{token}}
    + 0.1\,\mathcal{L}_{\mathrm{progress}}
    + \mathcal{L}_{\mathrm{action}}.
  \label{eq:supp_he_training_objective}
\end{equation}
The token loss sums the separately normalized cross-entropy terms for \texttt{DECISION} and \texttt{EXECUTE}, including the end-of-sequence token where supervised. The progress loss is the sum of the absolute and relative terms defined above. The action loss is a flow-matching loss computed over the valid action targets. The action loss also updates the shared vision encoder and VLM parameters.

\textbf{Training setup.} Each batch of 256 contains 64 complete Pick plan samples, 16 Pick subplan samples, 48 Pick atomic skill samples, 104 Place atomic skill samples, and 24 atomic counterfactual samples. We initialize from the \(\pi_{0.5}\) base model. The Place comparison uses the checkpoint at 5k training updates (Appendix~\ref{sec:supp_across_subtask_place}).

\subsection{Per-task mitigation results}
\label{sec:supp_mitigation_results}

We compare PlanMix (CF=22, Pick-only), Stage-CF, and HE on the same 217 Place instances across 11 task types (Table~\ref{tab:supp_mitigation_results}). Appendix~\ref{sec:supp_across_subtask_place} provides the checkpoints and evaluation protocol. At the same checkpoints, Stage-CF succeeds on 76, 68, and 75 of the 217 instances across the three seeds (\(33.64\pm2.01\)\%), and HE succeeds on 137, 122, and 135 (\(60.52\pm3.75\)\%). Values are means across seeds with sample standard deviations in percentage points. Both methods exceed Pick-only at every matched seed, with mean gains of 25.81 and 52.69 percentage points, respectively (Table~\ref{tab:supp_place_seed_replication}).

\makeatletter
\if@firstcolumn
  \newpage
\fi
\makeatother
\begin{table}[H]
  \caption{Place success rates (\%) by task type. \(N\) denotes the number of instances per task type. Overall success is computed across all 217 instances. Bold indicates the highest rate in each row.}
  \label{tab:supp_mitigation_results}
  \centering
  \small
  \setlength{\tabcolsep}{1.6pt}
  \begin{tabular*}{\columnwidth}{@{\extracolsep{\fill}}lrrrr@{}}
    \toprule
    \textbf{Place task type} & \(N\) & \multicolumn{3}{c@{}}{\textbf{Success rate (\%)}} \\
    \cmidrule(l){3-5}
    & & \suppTableHeader{PlanMix\\(CF=22, Pick-only)} & \textbf{Stage-CF} & \textbf{HE} \\
    \midrule
    CounterToCabinet & 100 & 1.00 & 27.00 & \textbf{79.00} \\
    CabinetToCounter & 21 & 4.80 & 14.30 & \textbf{81.00} \\
    FridgeDrawerToShelf & 16 & 25.00 & \textbf{87.50} & 62.50 \\
    CounterToMicrowave & 10 & 20.00 & 50.00 & \textbf{60.00} \\
    DrawerToCounter & 10 & 30.00 & 50.00 & \textbf{90.00} \\
    CounterToStove & 10 & \textbf{10.00} & 0.00 & \textbf{10.00} \\
    SinkToCounter & 10 & 20.00 & \textbf{50.00} & 10.00 \\
    ToasterToCounter & 10 & 20.00 & 30.00 & \textbf{40.00} \\
    StoveToCounter & 10 & 10.00 & \textbf{70.00} & 60.00 \\
    CounterToStandMixer & 10 & 20.00 & \textbf{50.00} & 10.00 \\
    MicrowaveToCounter & 10 & 10.00 & 20.00 & \textbf{30.00} \\
    \midrule
    \textbf{Overall} & \textbf{217} & 9.20 & 35.00 & \textbf{63.10} \\
    \bottomrule
  \end{tabular*}
\end{table}

\end{document}